\pdfoutput=1
\documentclass[10pt,twocolumn,letterpaper]{article}

\usepackage[pagenumbers]{cvpr}

\usepackage{cuted}    
\usepackage{currfile} 
\usepackage{caption}  

\usepackage{amsmath}
\usepackage{amssymb}
\usepackage{booktabs}
\usepackage{multirow}
\usepackage{colortbl}
\usepackage{xspace}
\usepackage{etoolbox}
\usepackage{xcolor}
\usepackage{microtype}

\definecolor{memblue}{RGB}{62,106,168}

\newcommand{\phase}{PHASE\xspace}

\newcommand{\pxvla}{PHASE-X-VLA\xspace}
\newcommand{\pturbo}{PHASE-TurboVLA\xspace}
\newcommand{\pvm}{PHASE-VM\xspace}
\newcommand{\pqwen}{PHASE-QwenOFT\xspace}
\newcommand{\powam}{PHASE-OpenWAM\xspace}

\newcommand{\obs}{o}
\newcommand{\hist}{\mathcal{H}}
\newcommand{\Enc}{E_{\theta}}
\newcommand{\Mem}{F}
\newcommand{\Read}{R_{\phi}}
\newcommand{\R}{\mathbb{R}}

\newcommand{\best}[1]{\textbf{#1}}

\newcommand{\gr}[1]{{\color{black!55}#1}}
\definecolor{oursbg}{RGB}{238,243,250}
\newcommand{\ours}{\rowcolor{oursbg}}

\definecolor{cvprblue}{rgb}{0.21,0.49,0.74}
\usepackage[breaklinks,colorlinks,allcolors=cvprblue]{hyperref}
\hypersetup{
    pdftitle={PHASE: History-Aware Perception for Memory-Dependent Robot Manipulation},
    pdfauthor={Zhiwei Yang, Qingda Hu, Wanruo Zhang, Bingqian Wu, Shanshuai Yuan, Hanwen Huang, Bobin Niu, Zihan Li, Moyang Liu, Ziwei He, Jieru Zhao, Wenchao Ding}
}

\makeatletter
\patchcmd{\@maketitle}{\vskip .375in}{\vspace*{-0.43in}}{}{}
\patchcmd{\@maketitle}{\vspace*{24pt}}{\vspace*{14pt}}{}{}
\patchcmd{\@maketitle}{\vskip .5em}{}{}{}
\patchcmd{\@maketitle}{\vspace*{12pt}}{\vspace*{-10pt}}{}{}
\patchcmd{\abstract}{\vspace*{12pt}}{\vspace*{3.3pt}}{}{}

\makeatother
\newcommand\blfootnote[1]{%
  \begingroup
  \renewcommand\thefootnote{}\footnote{#1}%
  \addtocounter{footnote}{-1}%
  \endgroup
}

\title{PHASE: History-Aware Perception for Memory-Dependent Robot Manipulation}

\author{%
\normalsize
Zhiwei Yang$^{1,2,3,*}$ \quad
Qingda Hu$^{1,3,*}$ \quad
Wanruo Zhang$^{4,*}$ \quad
Bingqian Wu$^{2,5}$ \quad
Shanshuai Yuan$^{1,3}$ \quad
Hanwen Huang$^{1,3}$ \\[2pt]
\normalsize
Bobin Niu$^{1,3}$ \quad
Zihan Li$^{1}$ \quad
Moyang Liu$^{3,6}$ \quad
Ziwei He$^{2}$ \quad
Jieru Zhao$^{4}$ \quad
Wenchao Ding$^{1,3,\dagger}$ \\[4pt]
\small
$^1$Fudan University \qquad
$^2$Shanghai Innovation Institute \qquad
$^3$Tars Robotics \\[1pt]
\small
$^4$Shanghai Jiao Tong University \qquad
$^5$Westlake University \qquad
$^6$Beihang University \\[3pt]
\small
Project Page: \href{https://phase-policy.github.io/}{PHASE}
}

\begin{document}
\maketitle
\begin{strip}
\centering
\includegraphics[width=\textwidth]{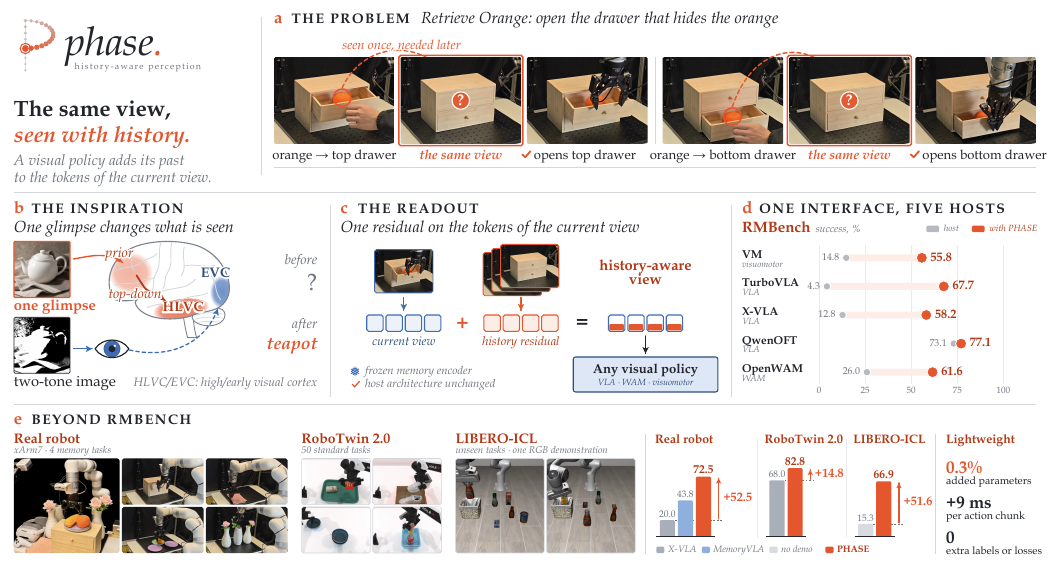}
\vspace{-5.5pt}
\captionsetup{hypcap=false}
\captionof{figure}{\textbf{History-conditioned visual modulation.} \textbf{(a)}~In the real-robot task Retrieve Orange, the orange is seen before the drawers close; two episodes then pass through the same view and require different actions. \textbf{(b)}~After a glimpse of a clear photograph, a top-down prior lets the same two-tone image be seen as a teapot~\cite{hachisuka2026oneshot}. \textbf{(c)}~\phase adds a residual read from the history to the visual tokens of the current view and leaves the host unchanged. \textbf{(d)}~RMBench success of five hosts trained with the same recipe without and with \phase. \textbf{(e)}~Beyond RMBench: success on four real-robot memory tasks, on the 50 standard RoboTwin~2.0 tasks in clean scenes and on LIBERO-ICL, where held-out LIBERO-Object tasks are read from one RGB demonstration; right, the overhead of the readout on \pxvla.}
\captionsetup{hypcap=true}
\label{fig:teaser}
\vspace{3pt}
\end{strip}

\begin{abstract}
In memory-dependent manipulation, the same view can arise at different stages of a task and call for different actions, which vision-language-action (VLA) policies acting on the present observation cannot tell apart.\blfootnote{$^*$Equal contribution. \quad $^\dagger$Corresponding author.}
Inspired by one-shot perceptual learning in humans, where a single glimpse of a clear image reshapes how visual cortex represents an ambiguous one, we present PHASE (Perception with History-Aware State Encoding), which treats memory as a context of perception rather than as extra content for a planner or action model.
A frozen auxiliary encoder writes the past once into a compact cache, and the current frame reads this history to modulate the policy's own visual tokens, leaving the host architecture intact.
The native encoder can thus be fine-tuned or frozen independently of the memory, and training is a single stage with the host's own objective, without annotations or auxiliary losses.
PHASE improves all five hosts we test, spanning visuomotor policies, VLAs and a WAM: PHASE-QwenOFT reaches 77.1\% average success on RMBench, the state of the art among annotation-free VLA policies, and PHASE raises X-VLA from 12.8\% to 58.2\% with 0.3\% added trainable parameters and OpenWAM from 26.0\% to 61.6\%.
On a real xArm7, PHASE raises X-VLA from 20.0\% to 72.5\% over four memory-dependent tasks.
It also raises X-VLA from 68.0\% to 82.8\% on the 50 standard RoboTwin~2.0 tasks in clean scenes.
The same interface also reads demonstrations: given one RGB-only demonstration, a VLA's success on unseen tasks rises from 15.3\% to 66.9\%, showing the potential of PHASE for in-context imitation.
\end{abstract}

\section{Introduction}
\label{sec:intro}

Much of what people do at home depends on what happened a moment ago: whether the salt is already in the pot, which drawer the keys went into, how many spoons of sugar are already in the cup.
A robot that helps with such chores meets the same problem.
It watches a person put an orange into one of two drawers and close it, and must then open that drawer and take the orange out (\cref{fig:teaser}a); once the drawers are closed, the camera shows the same scene whichever drawer holds the orange, and the correct action is determined only by what happened earlier.
A policy that acts on the present observation cannot resolve this ambiguity however capable it is: strong vision-language-action (VLA) models such as $\pi_{0.5}$~\cite{intelligence2025pi05} and X-VLA~\cite{zheng2025xvla} have reported success rates of 10.4\% and 9.8\%, respectively, on RMBench~\cite{chen2026rmbench}.

Existing memory mechanisms treat history as additional content for the decision maker.
Hierarchical systems keep it in a vision-language planner that tracks subtasks and instructs a controller~\cite{sridhar2025memer,chen2026rmbench}, which requires subtask supervision and a second model.
End-to-end methods retrieve stored history into the action generator or the backbone sequence, or keep past frames in the context of a video world model~\cite{shi2026memoryvla,hu2025pam,lei2026vpwem,gao2026gmp,yang2026eventvla,yang2026memorywam}, often with supervision beyond the demonstrated actions, such as keyframe labels or subgoal-derived question answering~\cite{yang2026eventvla,zhang2026mem4act}.
To keep long histories affordable, several train in stages: the policy's visual encoder is adapted with a short context, then frozen so that its features can be cached, and only then is the memory trained~\cite{torne2025ptp,hu2025pam,lei2026vpwem}, or memory and policy are updated in alternation around a frozen encoder~\cite{liu2026t2mem}. Whether the encoder is fine-tuned is then dictated by the cost of memory rather than by the task, although the better choice varies with the encoder, the data and the task~\cite{kim2024openvla,zhang2026vlm4vla,hansen2023pretraining,shang2024theia}.

Human vision suggests a different role for memory.
After a single look at a clear photograph, a previously unrecognizable two-tone version of it becomes easy to see, and this one-shot perceptual learning durably changes how high-level visual cortex represents the degraded image~\cite{hachisuka2026oneshot}; a computational model of the effect retrieves a stored prior and applies it as top-down conditioning of a DINOv2 vision transformer~\cite{oquab2024dinov2}.
Memory here is not an item to be looked up but a context that changes how the present is seen.
For a robot, the same view of two closed drawers should then be encoded differently depending on what happened before, and since every visual policy encodes its current observation, this can give any visual policy a memory, whatever its planner, backbone or action head.

We realize this idea in \phase (\textbf{P}erception with \textbf{H}istory-\textbf{A}ware \textbf{S}tate \textbf{E}ncoding) with two design choices.
First, history conditions the policy's own visual tokens: the current frame queries a compact history that keeps one global token per past frame, and the retrieved context is added as a residual to the native visual tokens, so the host architecture is untouched.
Second, memory encoding is decoupled from policy perception: a frozen auxiliary encoder writes the past into a cache once, while the policy's native encoder processes only the current frame and can be fine-tuned or frozen, whichever suits the task. Memory and policy are learned in a single run with the host's own objective, without annotations, auxiliary losses or a memory-only stage.

We integrate \phase into five hosts that cover the main families of embodied policies: \pvm, a visuomotor policy that we build to study the design in isolation, the compact VLA TurboVLA~\cite{xie2026turbovla}, X-VLA, QwenOFT~\cite{starvla2026} and the world action model OpenWAM~\cite{wang2026openwam}.
On the RMBench memory benchmark~\cite{chen2026rmbench}, \phase raises every host over the same host trained without it, by up to 63.4 points; \pqwen reaches 77.1\% average success, the state of the art among annotation-free VLA policies, \pxvla raises X-VLA from 12.8\% to 58.2\% with 0.3\% added trainable parameters, and \phase lifts OpenWAM from 26.0\% to 61.6\%.
The memory also helps where history is commonly thought unnecessary: on the 50 standard RoboTwin~2.0 tasks, \phase raises X-VLA from 68.0\% to 82.8\% in clean scenes.
On a real xArm7, \pxvla completes four memory-dependent tasks in 72.5\% of the trials, against 20.0\% for X-VLA.
Through the same interface, a VLA that reads one RGB-only demonstration raises its success on tasks unseen in training from 15.3\% to 66.9\%.
Our contributions are:
\begin{itemize}
\item \emph{Memory as a context of perception.} Inspired by one-shot perceptual learning in humans, we cast memory-dependent manipulation as history-conditioned visual modulation: what the robot has seen changes how it encodes what it sees now. Because every visual policy encodes its observation, memory becomes a plug-in for perception rather than a redesign of the planner, backbone or action head.
\item \emph{A memory that is cheap to keep and free to train.} \phase writes the past once into a compact cache through a frozen auxiliary encoder and lets a lightweight readout condition the native visual tokens without altering the host architecture. The host's own encoder stays free to be fine-tuned or frozen, and memory is learned in one stage with the host's objective, without annotations or auxiliary supervision.
\item \emph{Generality across embodied models and tasks.} \phase applies through the same interface to visuomotor policies, VLAs and world action models. It sets the state of the art among annotation-free VLA policies on RMBench, more than doubles the success of a world action model, carries over to a real robot, improves standard manipulation, and, by reading an RGB-only demonstration in place of the robot's own past, shows the potential for in-context imitation of unseen tasks.
\end{itemize}

\begin{figure*}[t]
\centering
\includegraphics[width=\textwidth]{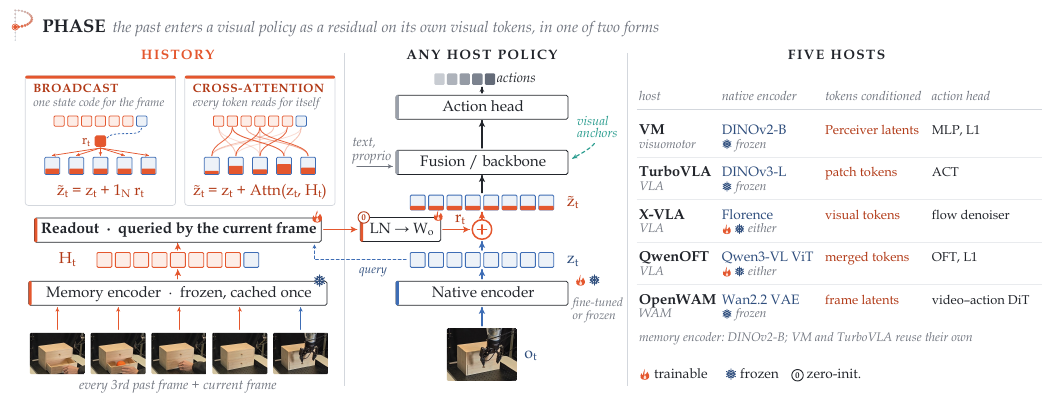}
\caption{\textbf{\phase.} A frozen memory encoder turns every third past frame and the current frame into one global token each, written once to a cache. The current frame queries this history, and the retrieved context is added to the native visual tokens of the host before its fusion module. Top left: in the broadcast form the current global token is the query and one state code is added to every visual token; in the cross-attention form every visual token queries the history, or an RGB demonstration, for its own residual. The host's encoder, fusion module and action head are unchanged, and its encoder can be fine-tuned or frozen. Right: the five hosts and the tokens they condition; a host can also read past frames through its native encoder, as QwenOFT does with three visual anchors.}
\label{fig:method}
\end{figure*}

\section{Related Work}
\label{sec:related}

\paragraph{Memory for robot manipulation.}
Most VLA models~\cite{kim2024openvla,black2024pi0,intelligence2025pi05,zheng2025xvla} act on the current observation or a short window and fail on non-Markovian tasks whose state the current frame does not determine~\cite{chen2026rmbench,cherepanov2025mikasa,dai2026robomme}.
Memory-augmented policies differ in where history enters the decision.
Hierarchical systems keep it in a vision-language planner that tracks subtasks and instructs a controller~\cite{sridhar2025memer,chen2026rmbench,torne2026mem,zhao2026mapwam}.
End-to-end policies feed it to the action generator or the backbone: MemoryVLA retrieves from a perceptual-cognitive memory bank~\cite{shi2026memoryvla}, PAM routes per-frame context into a flow-matching head~\cite{hu2025pam}, VPWEM, HAMLET and ContextVLA compress the past into compact tokens~\cite{lei2026vpwem,koo2026hamlet,jang2025contextvla}, Gated Memory Policy gates cross-attention to past trajectories~\cite{gao2026gmp}, SimpleMemVLA places a minute of raw video in a long-context backbone~\cite{yin2026simplememvla}, EventVLA and BPP keep sparse raw frames~\cite{yang2026eventvla,mark2026bpp}, Mem4Act consolidates history into latent tokens for the action expert~\cite{zhang2026mem4act}, T$^2$Mem compresses it into fast weights updated at test time~\cite{liu2026t2mem}, and SAM2Act+ and BridgeVLA++ add memories to 3D keyframe policies~\cite{fang2025sam2act,li2026bridgevlapp}. World action models give a pretrained video model past frames~\cite{li2026lingbotva}, event tokens~\cite{yang2026memorywam,wang2026dimwam} or task states written at skill boundaries~\cite{sun2026himemwam}.
Much of this progress rests on supervision beyond the demonstrated actions: subtask annotations for the planners of MemER and Mem-0 and for SimpleMemVLA, keyframe labels in EventVLA, sub-goal labels in BridgeVLA++, and subgoal-derived question answering in Mem4Act.
HAMLET and ContextVLA transfer across several pretrained VLAs~\cite{koo2026hamlet,jang2025contextvla} but summarize the past inside the vision-language backbone. \phase conditions the native visual tokens, which every visual policy has, learns from the demonstrations with the host's own objective, and applies unchanged to visuomotor policies, VLAs and world action models.

\paragraph{Visual encoders under long context.}
Whether to adapt the visual encoder during policy learning has no single answer: OpenVLA, VLM4VLA and Diffusion Policy find frozen encoders worse~\cite{kim2024openvla,zhang2026vlm4vla,chi2023diffusion}, whereas fine-tuning without augmentation lowers the behavior-cloning success of pretrained representations~\cite{hansen2023pretraining} and does not help DINOv2 on a real-robot task~\cite{shang2024theia}.
Over long histories, cost restricts the choice, as a trainable encoder must back-propagate through every stored frame; PTP, VPWEM, PAM and SAM2Act+ therefore adapt the encoder with short or no history and freeze it before the memory is learned~\cite{torne2025ptp,lei2026vpwem,hu2025pam,fang2025sam2act}.
\phase assigns memory to a frozen auxiliary encoder, so the native encoder can be fine-tuned or frozen independently.

\paragraph{In-context imitation learning.}
One-shot and in-context imitation methods condition a policy on demonstrations of a new task~\cite{duan2017oneshot,fu2025icrt,vosylius2025instant,yoo2025robossm}, usually including demonstration states and actions~\cite{nguyen2026iclr,ding2026contextflow,patel2026behavior}.
Video-conditioned policies drop demonstration actions but rely on dedicated alignment architectures and losses~\cite{jain2024vid2robot} or generate future observations before acting~\cite{chen2026host,zhou2026zerowam}.
\phase lets an existing VLA read an RGB-only demonstration into its visual tokens through the same interface as its history.

\section{Method}
\label{sec:method}

\subsection{Problem setup}
\label{sec:setup}
A language-conditioned policy observes an image $\obs_t$, an instruction $\ell$ and proprioception $q_t$, and predicts an action chunk $a_{t:t+H}$.
A visual policy first maps the image to tokens $z_t=\Enc(\obs_t)\in\R^{N\times D}$ with its native encoder and then decodes actions with a fusion module and action head, $a_{t:t+H}=\pi_\psi(z_t,\ell,q_t)$.
In memory-dependent tasks two time steps can share the same $(\obs_t,\ell,q_t)$ but require different actions, so no function of the current input alone solves them.
We keep $\pi_\psi$ and the form of its input fixed and make $z_t$ depend on the past (\cref{fig:method}).

\subsection{History-conditioned visual modulation}
\label{sec:modulation}
\paragraph{History tokens.}
A frozen memory encoder $\Mem$ summarizes a frame in one global token $h_\tau=\Mem(\obs_\tau)\in\R^{d}$; we use a DINO CLS token~\cite{oquab2024dinov2,simeoni2025dinov3} (\cref{sec:instances}).
The history at step $t$ samples frames with stride $s$ and always includes the current frame,
\begin{equation}
\hist_t=\{h_\tau : \tau\in\mathcal{P}_t\},\qquad \mathcal{P}_t=\{0,s,2s,\dots,\lfloor t/s\rfloor s\}\cup\{t\}.
\label{eq:history}
\end{equation}
The history is causal, and each token carries its environment step $\tau$ through rotary position embeddings~\cite{su2024roformer}, so episodes of different length and frame rate share one parameterization.

\paragraph{Residual readout.}
The current frame queries the history, and what it retrieves is added to its native visual tokens,
\begin{equation}
\tilde z_t = z_t + \Read(u_t,\hist_t),
\label{eq:readout}
\end{equation}
where the query $u_t$ distinguishes two forms of the readout $\Read$.
In the \emph{broadcast} form the query is the global token of the current frame, $u_t=h_t$: a single-layer causal transformer $T_\phi$ runs over $\hist_t$ with $h_t$ last, and its output at $h_t$, which has attended to every earlier history token, is a state code of the frame that is added to all $N$ visual tokens,
\begin{equation}
\Read(h_t,\hist_t)=\mathbf{1}_N\,\mathrm{LN}\big(T_\phi(\hist_t)_t\big)\,W_o .
\label{eq:broadcast}
\end{equation}
In the \emph{cross-attention} form the query is the native visual tokens themselves, $u_t=z_t$, and every token retrieves its own context,
\begin{equation}
\Read(z_t,\hist_t)=\mathrm{softmax}\!\Big(\tfrac{(z_tW_q)(H_tW_k)^{\!\top}}{\sqrt{d_k}}\Big)\,H_tW_v\,W_o ,
\label{eq:cross}
\end{equation}
where $H_t$ stacks the tokens of $\hist_t$ and rotary embeddings place queries and keys at their environment steps.
In both forms $\tilde z_t$ has the shape of $z_t$: the policy acts on it as $a_{t:t+H}=\pi_\psi(\tilde z_t,\ell,q_t)$, and the host architecture is unchanged.
For a pretrained host, $W_o$ is initialized to zero, so that fine-tuning starts from the pretrained model, as in zero-initialized adapters~\cite{alayrac2022flamingo,zhang2023controlnet}.

\subsection{Decoupling memory from perception}
\label{sec:decouple}
\paragraph{Written once, read at every step.}
Because $\Mem$ is frozen, a history token never changes after it is written.
For training, the tokens of the dataset are extracted once (15\,min on one GPU and 0.85\,GB for the 277k frames of RMBench), and every sample reads its history from this cache.
At deployment, $\Mem$ runs only on the frames that enter $\mathcal{P}_t$: every $s$-th frame, encoded while the robot executes the current action chunk, and the frame at which the policy acts; their keys and values are appended to a cache that is cleared at episode reset.
The native encoder $\Enc$ sees only the current frame and can be fine-tuned or frozen, whichever suits the host and the task; the history is read from the same cache either way.

\paragraph{One training run.}
The readout, the native encoder and the policy are optimized together with the host's own objective $\mathcal{L}_{\text{host}}$ (L1 regression, ACT, flow denoising, or joint video--action denoising),
\begin{equation}
\min_{\theta,\phi,\psi}\ \mathbb{E}\Big[\mathcal{L}_{\text{host}}\big(\pi_\psi(\Enc(\obs_t)+\Read(u_t,\hist_t),\,\ell,\,q_t),\ a_{t:t+H}\big)\Big],
\label{eq:objective}
\end{equation}
in which $\hist_t$ is a constant read from the cache and no term supervises the memory.
Gradients reach $\Enc$ through the current frame alone; a trainable memory encoder would instead back-propagate through all $|\mathcal{P}_t|$ frames, which makes a training step of \pvm 213$\times$ slower (\cref{sec:cost}).
Unlike in staged recipes~\cite{torne2025ptp,hu2025pam,lei2026vpwem,liu2026t2mem}, freezing is a choice: a fine-tuned native encoder adapts while the memory is being learned.

\subsection{Instantiations}
\label{sec:instances}
The five hosts (\cref{fig:method}, right) widen the scope of the interface step by step.
\textbf{\pvm} is a visuomotor policy that we build to study the design in isolation: a Perceiver~\cite{jaegle2021perceiver} compresses each camera's frozen DINOv2-B patch tokens into one latent, the readout is added to it, and a fusion transformer with an MLP head regresses action chunks.
\textbf{\pturbo} carries the design to an existing VLA, adding the readout to the patch tokens of TurboVLA's DINOv3-L encoder~\cite{xie2026turbovla,simeoni2025dinov3}, which we freeze, and keeping its language fusion and ACT head~\cite{zhao2023act}.
In these two hosts one frozen DINO encoder serves both perception and memory.
The other three keep encoders of their own, which decouples memory from perception: their history is written by an external DINOv2-B.
\textbf{\pxvla} adds the readout to the Florence visual tokens~\cite{xiao2024florence2} of X-VLA~\cite{zheng2025xvla} before the image--text encoder, so the multimodal encoder already sees history-aware tokens.
\textbf{\pqwen} adds it to the merged visual tokens of the current image in QwenOFT~\cite{starvla2026} on Qwen3-VL-4B~\cite{bai2025qwen3vl}, before the language model; this host is the anchor-only configuration of EventVLA~\cite{yang2026eventvla}, whose VLM also receives three past frames as visual anchors, so it tests \phase beside a memory the host already has.
\textbf{\powam} adds it to the VAE latents of the clean conditioning frame of OpenWAM-$\alpha$~\cite{wang2026openwam}, before the joint blocks in which a Wan2.2-TI2V-5B video stream~\cite{wan2025wan,wan2025wan22} and an action DiT predict future frames and actions.

\subsection{In-context imitation}
\label{sec:icl}
\cref{eq:readout} does not depend on where the context comes from.
For in-context imitation the context is an RGB demonstration of the target task, $\mathcal{G}=\{\Mem(d_k)\}$, encoded with learnable source embeddings and normalized-progress positions and read by cross-attention; demonstration actions and states are never used.
The readout can take the demonstration alone, $\Read(z_t,\mathcal{G})$; history and demonstration together in a \emph{joint} readout $\Read(z_t,\hist_t\cup\mathcal{G})$, where they compete in one attention; or the two in turn in a \emph{sequential} readout, in which the visual tokens first read their own history and then query the demonstration with the updated tokens,
\begin{equation}
z'_t = z_t+\Read(z_t,\hist_t),\qquad \tilde z_t = z'_t+R_{\phi'}(z'_t,\mathcal{G}).
\label{eq:icl}
\end{equation}

\section{Experiments}
\label{sec:experiments}

\subsection{Setup}
\label{sec:exp_setup}
\paragraph{Benchmarks.}
RMBench~\cite{chen2026rmbench} contains nine memory-dependent bimanual tasks built within the RoboTwin~2.0 framework~\cite{chen2025robotwin2}, five that depend on a single past event and four that require tracking several. Each policy is trained jointly on 50 demonstrations per task and evaluated on 100 rollouts per task with unseen instructions. On the 50 standard RoboTwin~2.0 tasks we follow the leaderboard protocol~\cite{robotwin2leaderboard}: one policy is trained on 50 clean demonstrations per task and evaluated on 100 rollouts per task in clean and in randomized scenes.

\paragraph{Implementation.}
\pxvla starts from X-VLA-Pt and reads a stride-3 head-camera history. Unless stated otherwise it uses the cross-attention readout; \pxvla\,+\,VA denotes the broadcast readout combined with visual anchors (\cref{sec:main}). It is trained for 50k updates with batch 64 on RMBench and, on RoboTwin, with three cameras for 60k updates with batch 128. The other hosts follow the official configurations of their base models. Every host is also trained with the same recipe without the history readout; camera inputs and further details are in the supplementary material.

\subsection{Memory-dependent manipulation}
\label{sec:main}
\begin{table*}[t]
\caption{\textbf{Success rates (\%) on RMBench.} The first five tasks depend on a single past event, the last four on several. Memory: where history enters (VA: the three fixed visual anchors of EventVLA; WM: a video world model). Labels: annotations beyond the demonstrations. Params: inference networks. w/o: the same host trained with the same recipe without the history readout. Baselines are from RMBench, EventVLA ($^\dagger$), MemoryWAM ($^\ddagger$) or the original papers, and X-VLA is trained with the recipe of \pxvla; --: not reported. Gray: prior methods that use additional labels or a video world model; bold: best among the remaining policies.}
\label{tab:main}
\centering
\footnotesize
\setlength{\tabcolsep}{3.1pt}
\begin{tabular}{@{}lllccccccccccc|c@{}}
\toprule
Method & Memory & Labels & Params & Obs. & Rearr. & Put & Swap B. & Swap T & Battery & Rank & Cover & Press & Avg. & w/o \\
\midrule
$\pi_{0.5}$~\cite{intelligence2025pi05} & -- & -- & 3.3B & 9 & 13 & 11 & 24 & 15 & 16 & 6 & 0 & 0 & 10.4 & \\
X-VLA~\cite{zheng2025xvla} & -- & -- & 0.9B & 4 & 22 & 15 & 7 & 1 & 33 & 24 & 9 & 0 & 12.8 & \\
\midrule
\gr{MemER~\cite{sridhar2025memer}} & \gr{planner} & \gr{\checkmark} & \gr{12B} & \gr{7} & \gr{17} & \gr{0} & \gr{14} & \gr{7} & \gr{27} & \gr{0} & \gr{6} & \gr{0} & \gr{8.7} & \\
\gr{Mem-0~\cite{chen2026rmbench}} & \gr{planner} & \gr{\checkmark} & \gr{11B} & \gr{4} & \gr{89} & \gr{90} & \gr{67} & \gr{14} & \gr{28} & \gr{18} & \gr{68} & \gr{0} & \gr{42.0} & \\
MemoryVLA$^\dagger$~\cite{shi2026memoryvla} & action head & -- & 4B & 2 & 53 & 81 & 76 & 9 & 33 & 53 & 69 & 0 & 41.7 & \\
\gr{EventVLA$^\dagger$~\cite{yang2026eventvla}} & \gr{VA + events} & \gr{\checkmark} & \gr{4B} & \gr{--} & \gr{--} & \gr{--} & \gr{--} & \gr{--} & \gr{--} & \gr{--} & \gr{--} & \gr{--} & \gr{66.7} & \\
EventVLA$^\dagger$, VA only & VA & -- & 4B & 21 & 96 & 95 & 96 & 87 & 35 & 81 & 97 & 3 & 67.8 & \\
\gr{Mem4Act~\cite{zhang2026mem4act}} & \gr{latent tokens} & \gr{\checkmark} & \gr{3.5B} & \gr{22} & \gr{99} & \gr{100} & \gr{100} & \gr{63} & \gr{29} & \gr{26} & \gr{100} & \gr{10} & \gr{61.0} & \\
\gr{SimpleMemVLA~\cite{yin2026simplememvla}} & \gr{video context} & \gr{\checkmark} & \gr{4B} & \gr{65} & \gr{100} & \gr{100} & \gr{100} & \gr{93} & \gr{90} & \gr{100} & \gr{98} & \gr{100} & \gr{94.0} & \\
\gr{BridgeVLA++~\cite{li2026bridgevlapp}} & \gr{3D keyframes} & \gr{\checkmark} & \gr{3.5B} & \gr{81} & \gr{100} & \gr{100} & \gr{99} & \gr{96} & \gr{96} & \gr{100} & \gr{99} & \gr{93} & \gr{96.0} & \\
\midrule
\gr{LingBot-VA$^\ddagger$~\cite{li2026lingbotva}} & \gr{WM} & \gr{--} & \gr{5.3B} & \gr{13} & \gr{100} & \gr{100} & \gr{99} & \gr{88} & \gr{41} & \gr{100} & \gr{79} & \gr{84} & \gr{78.2} & \\
\gr{MemoryWAM~\cite{yang2026memorywam}} & \gr{WM} & \gr{--} & \gr{6.0B} & \gr{27} & \gr{100} & \gr{100} & \gr{100} & \gr{94} & \gr{41} & \gr{100} & \gr{98} & \gr{87} & \gr{83.0} & \\
\gr{DiM-WAM~\cite{wang2026dimwam}} & \gr{WM} & \gr{--} & \gr{5.3B} & \gr{13} & \gr{99} & \gr{98} & \gr{96} & \gr{97} & \gr{48} & \gr{87} & \gr{56} & \gr{34} & \gr{69.8} & \\
\gr{MaP-WAM~\cite{zhao2026mapwam}} & \gr{planner + WM} & \gr{\checkmark} & \gr{15B} & \gr{19} & \gr{66} & \gr{100} & \gr{97} & \gr{96} & \gr{82} & \gr{94} & \gr{100} & \gr{96} & \gr{83.3} & \\
\midrule
\ours \pvm & perception & -- & 0.14B & 3 & 88 & \best{100} & 96 & 37 & 32 & 87 & 43 & 16 & 55.8 & \gr{14.8} \\
\ours \pturbo & perception & -- & 0.4B & 1 & 97 & \best{100} & \best{100} & 73 & 44 & 58 & 87 & \best{49} & 67.7 & \gr{4.3} \\
\ours \pxvla & perception & -- & 1.0B & 3 & 98 & 99 & \best{100} & 11 & 96 & 65 & 24 & 28 & 58.2 & \gr{12.8} \\
\ours \quad + VA & perception + VA & -- & 1.0B & 12 & \best{100} & \best{100} & \best{100} & 48 & \best{100} & 58 & 71 & 35 & 69.3 & \gr{59.0} \\
\ours \quad + VA, frozen tower & perception + VA & -- & 1.0B & 6 & \best{100} & \best{100} & \best{100} & 77 & 98 & 88 & 82 & 10 & 73.4 & \\
\ours \pqwen & perception + VA & -- & 4.1B & 11 & 94 & \best{100} & 93 & \best{97} & 93 & \best{99} & \best{100} & 7 & \best{77.1} & \gr{73.1} \\
\ours \quad -- frozen tower & perception + VA & -- & 4.1B & \best{23} & 97 & 68 & 80 & 89 & 83 & 92 & 87 & 46 & 73.9 &  \\
\ours \powam & perception & -- & 6.1B & 16 & 90 & 98 & 99 & 9 & 92 & 98 & 35 & 17 & 61.6 & \gr{26.0} \\
\bottomrule
\end{tabular}
\end{table*}

\paragraph{\phase gives memory to every host.}
The history readout is the only difference between each host and its \phase version, and it raises all five (\cref{tab:main}): \pvm from 14.8\% to 55.8\%, \pturbo from 4.3\% to 67.7\%, \pxvla from 12.8\% to 58.2\%, \powam from 26.0\% to 61.6\%, and QwenOFT, whose host already reads visual anchors, from 73.1\% to 77.1\%. On every host, the single-event and the multi-event averages both improve.
The 77.1\% of \pqwen is the state of the art among annotation-free VLA policies: it is trained on the task demonstrations alone, as a single VLA, without the additional labels of BridgeVLA++, SimpleMemVLA and MaP-WAM, the video world models of MemoryWAM and LingBot-VA, or an agent orchestrating several policies~\cite{huang2026roboharness}.
The 138M-parameter \pvm predicts action chunks at 51\,Hz.
Even on Press Button, which requires counting presses that look identical, \pturbo reaches 49\% and \pqwen with a frozen tower 46\%, against at most 7\% for any host without the readout.

\paragraph{\phase composes with other memory mechanisms.}
Because \phase conditions the native visual tokens, it leaves any memory pathway of the host in place. We test this with visual anchors (VA), the three fixed frames $\{\obs_0,\obs_{t-30},\obs_{t-15}\}$ that EventVLA~\cite{yang2026eventvla} gives its policy, under two integrations.
In QwenOFT the anchors enter the VLM as image inputs; adding \phase to this anchor-only host raises it from 73.1\% to 77.1\%, with Put Back Block rising from 68\% to 100\%.
In X-VLA the Florence tower encodes the anchors, and the output of the image--text encoder retrieves their tokens through a cross-attention residual. Either mechanism alone lifts X-VLA from 12.8\% to a similar level, 59.0\% with the anchors and 58.2\% with \phase; together they reach 69.3\%, and 73.4\% with a frozen visual tower, so the two memories carry complementary information.
The same anchors give a like-for-like comparison with keyframe selection. The event memory of EventVLA, which selects frames with a model trained on keyframe labels, moves its anchor-only host from 67.8\% to 66.7\%, whereas \phase adds 4.0 and 10.3 points on the two anchor interfaces: a keyframe memory must decide when a frame arrives whether it will matter later~\cite{yin2026simplememvla}, while \phase keeps every sampled frame and selects at decision time.

\subsection{Standard manipulation}
\label{sec:robotwin}
\begin{table}[t]
\caption{\textbf{Success rates (\%) on the 50 RoboTwin~2.0 tasks}, trained on clean demonstrations and evaluated in clean and randomized scenes, 100 rollouts per task. Baselines are from the RoboTwin~2.0 leaderboard~\cite{robotwin2leaderboard}.}
\label{tab:robotwin}
\centering
\footnotesize
\setlength{\tabcolsep}{4pt}
\begin{tabular}{@{}lcc@{}}
\toprule
Method & Clean & Randomized \\
\midrule
$\pi_{0.5}$~\cite{intelligence2025pi05} & 70.7 & \best{46.0} \\
Spatial Forcing~\cite{li2026spatialforcing} & 77.2 & 26.7 \\
EventVLA~\cite{yang2026eventvla} & 65.6 & 15.7 \\
X-WAM & 70.0 & 25.8 \\
FastWAM & 77.8 & 1.9 \\
\midrule
X-VLA~\cite{zheng2025xvla} & 68.0 & 21.0 \\
\ours \pxvla & \best{82.8} & 23.9 \\
\bottomrule
\end{tabular}
\end{table}

Adding history to imitation policies can hurt: a policy may copy past actions instead of reading the scene~\cite{dehaan2019causal,wen2020copycat,torne2025ptp}, and naive multi-frame input lowers the success of VLAs on standard benchmarks~\cite{koo2026hamlet}.
\phase instead improves standard manipulation (\cref{tab:robotwin}). On the 50 RoboTwin~2.0 tasks it raises X-VLA from 68.0\% to 82.8\% in clean scenes and from 21.0\% to 23.9\% in randomized scenes. The gain is broad rather than carried by a few tasks: 40 of the 50 clean tasks improve, 23 of them by ten points or more, and none of the six that drop loses more than six points. History enters only as a residual on the host's own visual tokens, which leaves its reading of the current scene in place; the breadth of the gain suggests that this history also carries cues, such as how far a motion has progressed, that a single frame lacks.
Standard tasks are also not free of state ambiguity: in Click Alarmclock (62\% to 99\%), the arm above the clock sees the same image before the press and after it. \phase resolves such cases while raising, rather than trading away, the host's standard manipulation performance.
The 1.0B \pxvla exceeds $\pi_{0.5}$ and the world action models X-WAM and FastWAM in clean scenes. An added component can trade one setting for the other, as Spatial Forcing raises $\pi_{0.5}$ by 6.5 points in clean scenes and lowers it by 19.3 in randomized ones; \phase raises X-VLA in both.

\subsection{What makes history-aware perception work}
\label{sec:analysis}
\begin{figure*}[t]
\centering
\includegraphics[width=\textwidth]{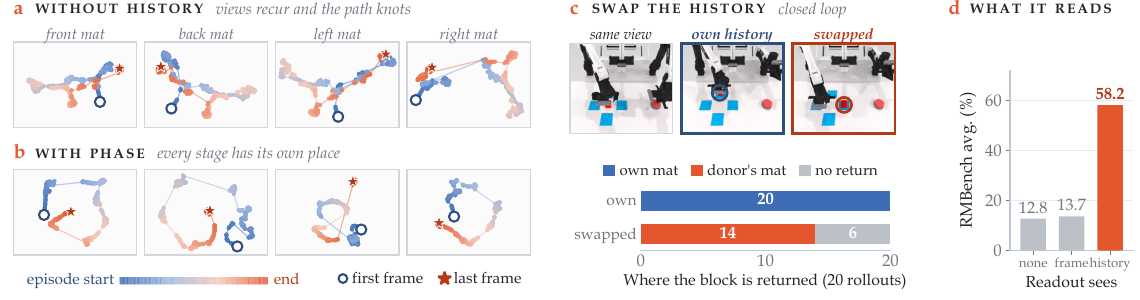}
\caption{\textbf{History untangles recurring views.} \textbf{(a, b)}~t-SNE of the head-camera CLS of \pvm over four Put Back Block episodes, before (a) and after (b) the history readout. Panels are fit separately and named after the mat on which the block starts. \textbf{(c)}~Closed-loop history swap on \pxvla: from the same view and identical inputs, the policy returns the block to its own mat with its own history and to the donor's mat with a swapped one (rings; 20 unseen scenes). \textbf{(d)}~RMBench success of X-VLA without the readout, with a readout that sees only the current frame, and with the history.}
\label{fig:state}
\end{figure*}

\begin{figure*}[t]
\centering
\includegraphics[width=\textwidth]{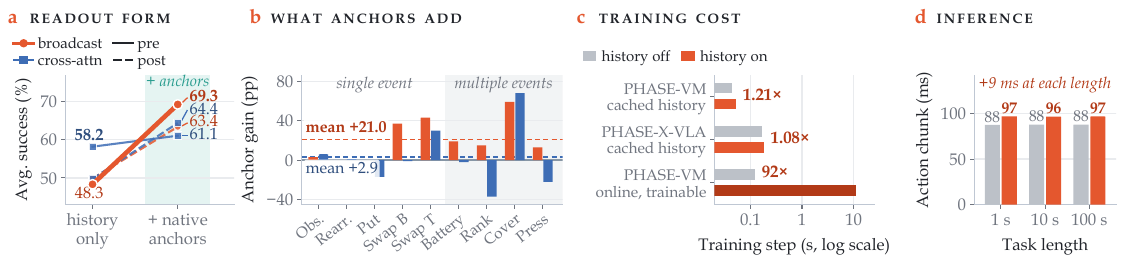}
\caption{\textbf{Design analysis and cost.} \textbf{(a)}~RMBench success of \pxvla for the two readout forms injected before (pre) or after (post) the image--text encoder, with the history alone and with three Florence-encoded visual anchors. \textbf{(b)}~Per-task change from adding the anchors (pre-injection); dashed lines show the means. \textbf{(c)}~Training step time with history off and on, for a cached history on \pvm (one RTX~4090) and \pxvla (broadcast, four H200) and for a trainable encoder with online history on \pvm; labels give the on/off ratio. \textbf{(d)}~Time for \pxvla to generate an action chunk with the readout off and on, 1, 10 and 100\,s into a task (30, 300 and 3{,}000 steps at 30\,Hz control; RTX~4090).}
\label{fig:analysis}
\end{figure*}

\paragraph{History untangles recurring views.}
Within one Put Back Block episode the same view arises at several stages: the block rests at the centre before and after the button is pressed, the arm passes through the same poses on its way to and from the button, and the final scene repeats the first. In the raw CLS space of \pvm an episode therefore folds back on itself and its stages knot together (\cref{fig:state}a): for 20\% of the frames, the most similar frame at least 15 steps earlier lies more than a quarter of the episode in the past. The history readout unties the knot: each episode opens into a path on which no stage revisits another (\cref{fig:state}b), and this fraction falls to 7\%. As in one-shot perceptual learning, the same input is represented differently once it is seen in the context of what came before.

\paragraph{The action follows the history.}
We swap the history in closed loop. When the block lies at the centre and the button has been pressed, we replace the past history tokens of a \pxvla rollout with those of an episode whose block started on a different mat, and leave the current frame, proprioception, instruction and sampling noise untouched. Over 20 unseen scenes, the policy with its own history returns the block to its original mat 20 times. With the swapped history it never does: it places the block on the donor's mat in 14 rollouts and completes no valid placement in the other six (\cref{fig:state}c). Identical inputs thus lead to different actions, and the history decides which.
The gain comes from the history rather than from the added module: with the same parameters and the same DINOv2 input but only the current frame's token to read, \pxvla reaches 13.7\%, against 12.8\% for X-VLA and 58.2\% with the history (\cref{fig:state}d).

\paragraph{Readout form and native anchors.}
When the history is the only source of the past, cross-attention before the image--text encoder is the strongest configuration (58.2\%, against 48.3--49.9\% for the others), since each visual token retrieves what it needs.
With anchors encoded by the native Florence tower, the broadcast state code injected before the image--text encoder is best (69.3\%, \cref{fig:analysis}a).
\Cref{fig:analysis}b locates the difference: adding anchors helps both readouts on Swap T and Cover Blocks, but on the progress-tracking tasks the broadcast readout gains (Rank $+15$, Press $+13$) while cross-attention loses (Rank $-37$, Press $-22$).
We therefore use cross-attention when \phase is the only memory, and the broadcast code, which adds one task-state vector and leaves the spatial content of each token to the anchors, when the host has native anchors.
A residual is also at least as accurate as appending the readout as extra tokens (58.2\% against 57.6\% for cross-attention, 48.3\% against 38.1\% for broadcast) and leaves the sequence length of the host unchanged.

\paragraph{Frozen or fine-tuned perception.}
Because the memory bypasses the native encoder, fine-tuning it is a free choice, and the better choice differs between hosts: freezing the visual tower raises \pxvla\,+\,VA from 69.3\% to 73.4\% but lowers \pqwen from 77.1\% to 73.9\% (\cref{tab:main}); both read the same cached history. Memory and policy are also best learned together: with the same number of updates, a staged variant that follows the alternating memory--policy schedule of T$^2$Mem~\cite{liu2026t2mem}, training first without memory and then alternating memory and policy updates, reaches 32.3\% against 49.9\% for joint training.

\begin{figure*}[t]
\centering
\includegraphics[width=\textwidth]{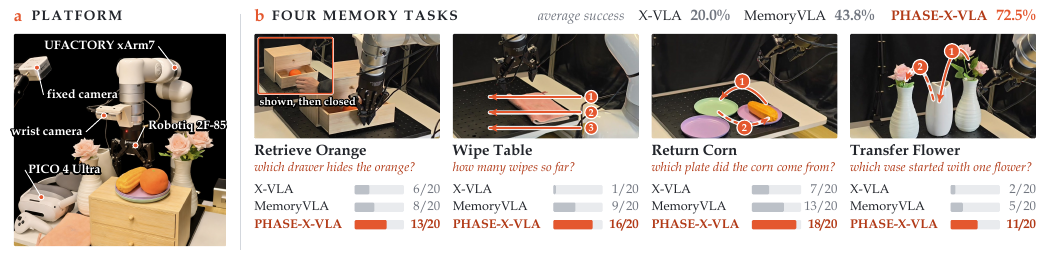}
\caption{\textbf{Real-robot experiments.} \textbf{(a)}~The xArm7 platform; demonstrations are teleoperated with a PICO~4 Ultra. \textbf{(b)}~The four memory-dependent tasks with what must be remembered, and successes over 20 trials after training on 50 demonstrations per task.}
\label{fig:real}
\end{figure*}
\subsection{Cost}
\label{sec:cost}
With the history read from the cache, memory adds 21\% to the training step of \pvm (8\% on the larger X-VLA). Encoding the same history online with a trainable encoder slows its step 92$\times$, to 213$\times$ the cached step (\cref{fig:analysis}c).

On an RTX~4090, \pxvla generates a 30-step action chunk in 97\,ms, against 88\,ms with the readout disabled. Of the 9\,ms, 7\,ms are the DINOv2 pass on the current frame, and the readout over the cache is light enough that the time is unchanged 1, 10 and 100\,s into an episode at 30\,Hz control (30, 300 and 3{,}000 steps; \cref{fig:analysis}d), when the cache holds 1{,}001 tokens in 5.9\,MiB.

\subsection{In-context imitation}
\label{sec:icl_exp}
\begin{table}[t]
\caption{\textbf{In-context imitation on LIBERO-ICL} (success, \%): held-out LIBERO-Object tasks under the protocol of ICLR~\cite{nguyen2026iclr}. Demonstration: what a method reads from the demonstration besides its images; \phase reads only head-camera RGB, whereas ICRT and ICLR also read wrist images. ICRT and ICLR are the results reported by ICLR; ICLR is its reasoning-dropout variant. Three demonstrations $\times$ 50 initial states per task. Bold: best without demonstration states or actions.}
\label{tab:icl}
\centering
\footnotesize
\setlength{\tabcolsep}{3.0pt}
\resizebox{\linewidth}{!}{%
\begin{tabular}{@{}lccccccc@{}}
\toprule
 & \multicolumn{3}{c}{Demonstration} & & & & \\
\cmidrule(lr){2-4}
Method & State & Action & Trace & Soup & Dressing & Sauce & Avg. \\
\midrule
X-VLA-Pt, no fine-tuning & -- & -- & -- & 0.0 & 0.0 & 0.0 & \gr{0.0} \\
X-VLA, instruction only & -- & -- & -- & 46.0 & 0.0 & 0.0 & \gr{15.3} \\
\midrule
ICRT~\cite{fu2025icrt} & \checkmark & \checkmark & $\times$ & 0.0 & 66.0 & 67.3 & \gr{44.4} \\
ICLR~\cite{nguyen2026iclr} & \checkmark & \checkmark & \checkmark & 38.0 & 97.3 & 77.3 & \gr{70.9} \\
\midrule
\ours \phase, demonstration & $\times$ & $\times$ & $\times$ & 33.3 & 28.0 & 89.3 & 50.2 \\
\ours \phase, joint history + demo & $\times$ & $\times$ & $\times$ & 40.7 & 57.3 & \best{94.7} & 64.2 \\
\ours \phase, history $\to$ demo & $\times$ & $\times$ & $\times$ & \best{88.7} & \best{97.3} & 14.7 & \best{66.9} \\
\bottomrule
\end{tabular}}
\end{table}

Following ICLR~\cite{nguyen2026iclr}, we train X-VLA with the demonstration readout on seven of the ten LIBERO-Object tasks~\cite{liu2023libero} and evaluate on the other three, conditioning each rollout on one RGB demonstration without its actions or states; we call this setting LIBERO-ICL.
Reading the demonstration raises the success of an instruction-only X-VLA from 15.3\% to 50.2\%, and the sequential readout, which first reads the execution history and then queries the demonstration, reaches 66.9\%: the tokens locate the current stage of the task before looking up what to do next (\cref{tab:icl}).
From demonstration images alone, this exceeds ICRT by 22.5 points and comes within 4.0 points of ICLR, although both also read the demonstration's states and actions and ICLR additionally reads generated visual reasoning traces.
The context that modulates perception thus need not come from the robot's own past, which shows the potential of \phase for in-context imitation.

\subsection{Real-robot experiments}
\label{sec:real}
We deploy \pxvla on a UFACTORY xArm7 with a Robotiq 2F-85 gripper, a fixed RealSense D405 camera and a wrist RealSense D435i camera, on four memory-dependent tasks (\cref{fig:real}): retrieving an orange from the drawer in which a person hid it, wiping a table exactly three times, returning an ear of corn to the plate it came from, and moving a flower on to the vase that started with one.
With 50 demonstrations and 20 trials per task, \pxvla succeeds in 72.5\% of the trials, against 20.0\% for X-VLA and 43.8\% for MemoryVLA~\cite{shi2026memoryvla}.
On Retrieve Orange and Transfer Flower, which also require precise grasps of a drawer knob and a flower stem, the remaining failures include missed grasps after the correct drawer or vase has been chosen.

\section{Conclusion}
\label{sec:conclusion}

\phase treats memory as a context of perception: the current frame reads a compact, cached record of the past into the visual tokens of an otherwise unchanged host, learned in one stage with the host's own objective. It gives memory to visuomotor policies, VLAs and a world action model, reaches 77.1\% on RMBench, the state of the art among annotation-free VLA policies, raises a real robot from 20.0\% to 72.5\% on four memory-dependent tasks, improves standard manipulation on RoboTwin~2.0, and shows the potential for in-context imitation from RGB-only demonstrations.

\paragraph{Limitations and future work.}
The memory of \phase holds past visual observations only; writing past actions into the history is a natural extension, which we expect to help on tasks such as Press Button, where the robot must remember what it has done.
Our study of in-context imitation is a first demonstration, and its deeper investigation is left to future work.

\clearpage
{
    \small
    \bibliographystyle{ieeenat_fullname}
    \bibliography{main}
}

\clearpage
\setlength{\textfloatsep}{20pt plus 2pt minus 4pt}
\setlength{\dbltextfloatsep}{\textfloatsep}
\setlength{\floatsep}{12pt plus 2pt minus 2pt}
\setlength{\dblfloatsep}{\floatsep}
\setlength{\abovecaptionskip}{10pt}
\setlength{\stripsep}{15pt plus 2pt minus 2pt}
\setcounter{figure}{0}
\setcounter{table}{0}
\renewcommand{\thetable}{S\arabic{table}}
\renewcommand{\thefigure}{S\arabic{figure}}
\renewcommand{\theHtable}{S\arabic{table}}
\renewcommand{\theHfigure}{S\arabic{figure}}
\maketitlesupplementary
\appendix
\begin{strip}
\begin{minipage}{\textwidth}
This supplementary material is organized as follows:
\begin{itemize}[itemsep=0.55\baselineskip,topsep=0.5\baselineskip]
\item \cref{sec:supp_impl}: implementation details of the readouts and the five hosts.
\item \cref{sec:supp_results}: additional results on RMBench and RoboTwin~2.0, with the per-task results of the \pxvla configurations and of the hosts without the history readout, the protocols of the analysis and cost measurements, and the training recipes of memory policies.
\item \cref{sec:supp_real}: training, task instructions and rollouts of the real-robot experiments.
\item \cref{sec:supp_icl}: the protocol of in-context imitation on LIBERO-ICL.
\end{itemize}
\end{minipage}
\end{strip}

\section{Implementation details}
\label{sec:supp_impl}

\paragraph{Readouts.}
The two forms of the readout are those of Eqs.~(\ref{eq:broadcast}) and~(\ref{eq:cross}) of the main paper. \pvm, \pturbo, \pqwen and \powam use the broadcast form; \pxvla uses the cross-attention form, and the broadcast form when it is combined with visual anchors (Sec.~\ref{sec:main} of the main paper). The memory encoder of \pxvla, \pqwen and \powam is DINOv2 ViT-B/14 without registers on $224\times224$ frames. The broadcast readout is a single causal transformer layer (width 768, 12 heads, MLP ratio 2, rotary embeddings of the environment step) whose output at the current frame passes through LayerNorm and a zero-initialized linear map to the token width of the host. The cross-attention readout projects the visual tokens to queries over the history keys and values (width 768, 12 heads) and ends in a zero-initialized output projection. Both are trained with learning rate $10^{-4}$ from the first update. For the five hosts of Sec.~\ref{sec:instances} of the main paper, \cref{tab:supp_hosts_cfg} lists the form of the readout and where its residual enters.

\begin{table*}[t]
\caption{\textbf{\phase on the five hosts.} Form of the readout, tokens that receive the residual, their width, the trainable parameters added by the readout, and the training budget. In \pvm and \pturbo the readout is part of a policy trained with it.}
\label{tab:supp_hosts_cfg}
\centering
\footnotesize
\setlength{\tabcolsep}{8pt}
\begin{tabular}{@{}lllccl@{}}
\toprule
Host & Readout & Conditioned tokens & Width & Added & Training \\
\midrule
\pvm & broadcast & Perceiver latent per camera & 768 & -- & 150k updates, batch 64 \\
\pturbo & broadcast & DINOv3-L patch tokens & 1024 & -- & 55k updates, batch 64 \\
\pxvla & cross-attention & Florence visual tokens & 1024 & 2.8M & 50k updates, batch 64 \\
\pqwen & broadcast & merged visual tokens & 2560 & 6.7M & 100k updates, batch 32 \\
\powam & broadcast & VAE latents, clean frame & 3072 & 7.1M & 30 epochs, batch 256 \\
\bottomrule
\end{tabular}
\end{table*}

\begin{table*}[t]
\caption{\textbf{\pxvla configurations on RMBench} (success, \%, 100 rollouts per task). Inj.: the residual is added before (pre) or after (post) the image--text encoder. Shaded rows are the configurations of Tab.~\ref{tab:main} of the main paper.}
\label{tab:supp_all}
\centering
\footnotesize
\setlength{\tabcolsep}{4.5pt}
\begin{tabular}{@{}lllcccccccccc@{}}
\toprule
Readout & Inj. & Variant & Obs. & Rearr. & Put & Swap B. & Swap T & Battery & Rank & Cover & Press & Avg. \\
\midrule
\multicolumn{13}{@{}l}{\emph{History alone}} \\
\ours cross-attn. & pre & & 3 & 98 & 99 & 100 & 11 & 96 & 65 & 24 & 28 & \best{58.2} \\
cross-attn. & post & & 9 & 94 & 100 & 99 & 10 & 90 & 34 & 12 & 0 & 49.8 \\
broadcast & pre & & 9 & 100 & 100 & 63 & 5 & 81 & 43 & 12 & 22 & 48.3 \\
broadcast & post & & 12 & 76 & 84 & 97 & 6 & 86 & 62 & 17 & 9 & 49.9 \\
\midrule
\multicolumn{13}{@{}l}{\emph{Controls}} \\
cross-attn. & pre & current frame only & 5 & 36 & 7 & 17 & 3 & 48 & 2 & 5 & 0 & 13.7 \\
cross-attn. & pre & appended tokens & 7 & 100 & 100 & 100 & 5 & 100 & 86 & 19 & 1 & 57.6 \\
broadcast & pre & appended token & 7 & 93 & 86 & 69 & 9 & 45 & 22 & 11 & 1 & 38.1 \\
cross-attn. & pre & stride 1 & 10 & 90 & 100 & 97 & 12 & 96 & 57 & 22 & 0 & 53.8 \\
broadcast & post & staged training & 14 & 39 & 31 & 100 & 6 & 57 & 39 & 5 & 0 & 32.3 \\
\midrule
\multicolumn{13}{@{}l}{\emph{With visual anchors}} \\
-- & -- & anchors only & 10 & 100 & 100 & 100 & 33 & 83 & 0 & 100 & 5 & 59.0 \\
\ours broadcast & pre & & 12 & 100 & 100 & 100 & 48 & 100 & 58 & 71 & 35 & 69.3 \\
\ours broadcast & pre & frozen tower & 6 & 100 & 100 & 100 & 77 & 98 & 88 & 82 & 10 & \best{73.4} \\
broadcast & post & & 10 & 100 & 100 & 97 & 31 & 95 & 95 & 42 & 1 & 63.4 \\
broadcast & post & DINOv2 anchors & 9 & 92 & 80 & 96 & 4 & 95 & 38 & 2 & 0 & 46.2 \\
cross-attn. & pre & & 9 & 99 & 82 & 99 & 41 & 94 & 28 & 92 & 6 & 61.1 \\
cross-attn. & post & & 12 & 100 & 100 & 99 & 57 & 88 & 14 & 90 & 20 & 64.4 \\
\bottomrule
\end{tabular}
\end{table*}

\begin{table*}[t]
\caption{\textbf{Hosts without the history readout} on RMBench (success, \%, 100 rollouts per task), trained with the data and recipe of their \phase versions in Tab.~\ref{tab:main} of the main paper.}
\label{tab:supp_hosts}
\centering
\small
\setlength{\tabcolsep}{6pt}
\begin{tabular}{@{}lcccccccccc@{}}
\toprule
Model & Obs. & Rearr. & Put & Swap B. & Swap T & Battery & Rank & Cover & Press & Avg. \\
\midrule
VM & 1 & 18 & 32 & 4 & 12 & 22 & 23 & 18 & 3 & 14.8 \\
TurboVLA & 2 & 2 & 0 & 10 & 11 & 14 & 0 & 0 & 0 & 4.3 \\
QwenOFT, VA only & 12 & 88 & 68 & 99 & 97 & 93 & 94 & 100 & 7 & 73.1 \\
OpenWAM & 13 & 32 & 25 & 16 & 21 & 56 & 58 & 13 & 0 & 26.0 \\
\bottomrule
\end{tabular}
\end{table*}

\begin{table*}[t]
\caption{\textbf{Per-task success (\%) on RoboTwin~2.0.} X-VLA: leaderboard result~\cite{robotwin2leaderboard}; \phase: \pxvla with the cross-attention readout and no anchors. 100 rollouts per task and scene; better result per task and scene in \best{bold}.}
\label{tab:supp_robotwin}
\centering
\footnotesize
\setlength{\tabcolsep}{4pt}
\begin{tabular}{@{}lcccc@{\hspace{18pt}}lcccc@{}}
\toprule
 & \multicolumn{2}{c}{Clean} & \multicolumn{2}{c}{Randomized} & & \multicolumn{2}{c}{Clean} & \multicolumn{2}{c}{Randomized} \\
\cmidrule(lr){2-3}\cmidrule(lr){4-5}\cmidrule(lr){7-8}\cmidrule(lr){9-10}
Task & X-VLA & \phase & X-VLA & \phase & Task & X-VLA & \phase & X-VLA & \phase \\
\midrule
Adjust Bottle & \best{99} & \best{99} & \best{33} & 32 & Place Can Basket & 70 & \best{87} & 9 & \best{26} \\
Beat Block Hammer & 87 & \best{94} & 9 & \best{17} & Place Cans Plasticbox & 93 & \best{99} & \best{60} & 54 \\
Blocks Ranking RGB & 3 & \best{91} & 4 & \best{16} & Place Container Plate & 94 & \best{100} & 39 & \best{41} \\
Blocks Ranking Size & 56 & \best{71} & \best{25} & 13 & Place Dual Shoes & 30 & \best{67} & 12 & \best{27} \\
Click Alarmclock & 62 & \best{99} & 43 & \best{63} & Place Empty Cup & 90 & \best{97} & 16 & \best{26} \\
Click Bell & \best{100} & \best{100} & 63 & \best{68} & Place Fan & 63 & \best{71} & 1 & \best{29} \\
Dump Bin Bigbin & 83 & \best{97} & \best{41} & 8 & Place Mouse Pad & 53 & \best{56} & 0 & \best{2} \\
Grab Roller & \best{100} & 99 & \best{20} & 19 & Place Object Basket & 81 & \best{82} & 6 & \best{9} \\
Handover Block & 77 & \best{81} & \best{1.3} & 0 & Place Object Scale & 76 & \best{86} & 6 & \best{14} \\
Handover Mic & 98 & \best{99} & \best{1} & \best{1} & Place Object Stand & 91 & \best{95} & \best{43} & 33 \\
Hanging Mug & 19 & \best{40} & 2 & \best{6} & Place Phone Stand & \best{84} & 78 & 5 & \best{6} \\
Lift Pot & \best{96} & 93 & \best{15} & 2 & Place Shoe & 83 & \best{99} & 39 & \best{40} \\
Move Can Pot & 58 & \best{81} & 0 & \best{3} & Press Stapler & 87 & \best{92} & \best{73} & 70 \\
Move Pillbottle Pad & 66 & \best{95} & 3 & \best{5} & Put Bottles Dustbin & 47 & \best{78} & \best{20} & 1 \\
Move Playingcard Away & 84 & \best{98} & 5 & \best{9} & Put Object Cabinet & 41 & \best{42} & 21 & \best{24} \\
Move Stapler Pad & 42 & \best{57} & 0 & \best{4} & Rotate QRcode & 81 & \best{92} & 1 & \best{6} \\
Open Laptop & 85 & \best{90} & \best{16} & 9 & Scan Object & 57 & \best{84} & 9 & \best{19} \\
Open Microwave & \best{43} & 39 & 5 & \best{8} & Shake Bottle Horizontally & \best{100} & \best{100} & 78 & \best{80} \\
Pick Diverse Bottles & 50 & \best{73} & 30 & \best{49} & Shake Bottle & \best{100} & \best{100} & 76 & \best{79} \\
Pick Dual Bottles & 41 & \best{80} & 51 & \best{60} & Stack Blocks Three & 0 & \best{93} & 0 & \best{4} \\
Place A2B Left & 53 & \best{63} & 15 & \best{23} & Stack Blocks Two & 10 & \best{96} & 2 & \best{18} \\
Place A2B Right & 49 & \best{56} & 13 & \best{15} & Stack Bowls Three & 77 & \best{86} & 9 & \best{20} \\
Place Bread Basket & 85 & \best{88} & \best{52} & 45 & Stack Bowls Two & 85 & \best{96} & 15 & \best{20} \\
Place Bread Skillet & \best{89} & 87 & \best{17} & 16 & Stamp Seal & 50 & \best{58} & 2 & \best{8} \\
Place Burger Fries & 90 & \best{100} & 35 & \best{40} & Turn Switch & \best{40} & 34 & 6 & \best{9} \\
\midrule
 & & & & & Average & 68.0 & \best{82.8} & 21.0 & \best{23.9} \\
\bottomrule
\end{tabular}
\end{table*}

\paragraph{Cameras.}
On RMBench, \pvm and \pturbo read the head and both wrist cameras, and \pxvla, \pqwen and \powam read the head camera; on RoboTwin~2.0, \pxvla reads all three cameras. The history is always written from the head camera, except in \pvm and \pturbo, which keep one history per camera.

\paragraph{\pvm.}
Three RGB cameras ($240\times320$, center-cropped to $238\times308$) are encoded by a frozen DINOv2-B/14. Per camera, a Perceiver (one cross-attention and two blocks, 8 heads) compresses the 374 patch tokens into one 768-dimensional latent, and the broadcast readout reads the CLS history with stride 3; its output is added to the latent, projected to 512 dimensions and normalized. Three visual tokens, a language token (all-MiniLM-L6-v2) and a proprioception token are fused with 32 action queries by a four-layer transformer (width 512, 8 heads), and a residual MLP outputs $32\times14$ actions trained with an L1 loss. Training uses AdamW ($\beta{=}(0.9,0.95)$, weight decay $10^{-4}$), learning rate $10^{-4}$ with 1k warm-up steps and cosine decay to $10^{-5}$, FP32 and EMA 0.999. The policy has 138.3M parameters including the frozen DINOv2 and generates a 32-step action chunk in 19.6\,ms on one RTX~4090, i.e.\ at 51\,Hz.

\paragraph{\pturbo.}
A per-camera broadcast readout (width 1024, 16 heads, stride 3) is queried by the current DINOv3-L CLS token, and its output is added to the patch tokens before TurboVLA's vision projection. All TurboVLA weights are initialized from a RoboTwin-pretrained checkpoint, also for the host without the readout, and the EMA weights are evaluated.

\paragraph{\pxvla.}
The model is fine-tuned from X-VLA-Pt without color jitter; the VLM and the transformer core are frozen for the first 1k updates. With visual anchors (Sec.~\ref{sec:main} of the main paper), the Florence tower encodes the frames at $\{0,\max(0,t{-}30),\max(0,t{-}15)\}$, duplicates removed, and the output of the image--text encoder reads their tokens through a cross-attention residual (width 768, 12 heads, zero-initialized output projection); at deployment the Florence features of the first frame and of the last 31 steps are kept. The frozen-tower variant freezes the Florence visual tower throughout training.

\paragraph{\pqwen.}
The host is the anchor-only configuration of EventVLA~\cite{yang2026eventvla} with the head camera: the current frame and the three visual anchors enter Qwen3-VL-4B as images, and the keyframe memory is disabled. The broadcast residual is added to the merged visual tokens of the current image, after the vision merger and before the language model; anchor tokens, text and action queries receive no residual. The frozen-tower variant freezes the patch embedding, the position embedding and all transformer blocks of the vision tower.

\paragraph{\powam.}
The native and the \phase model both fine-tune the official foundation checkpoint of OpenWAM-$\alpha$~\cite{wang2026openwam} with the joint video--action loss of the host and the head image at $384\times320$. The broadcast residual is added to all patchified latent tokens of the clean conditioning frame before the joint blocks; future latents, text and proprioception are not modified.

\paragraph{Benchmarks.}
RMBench is evaluated in its clean-scene setting. On RoboTwin~2.0, \pxvla follows the X-VLA recipe of the benchmark, and its history is written from unaugmented head-camera frames.

\section{Additional results}
\label{sec:supp_results}

\paragraph{\pxvla configurations.}
\cref{tab:supp_all} gives the per-task results behind Sec.~\ref{sec:analysis} and Fig.~\ref{fig:analysis}a,b of the main paper. In the current-frame control, the readout keeps its parameters and its DINOv2 input but reads a history that contains only the token of the current frame. The appended-token variants pass the output of the readout to the image--text encoder as additional tokens instead of adding it to the visual tokens, which lengthens the visual sequence from 50 to 100 tokens for cross-attention and to 51 for broadcast. Following the alternating training strategy of T$^2$Mem~\cite{liu2026t2mem}, we train our staged variant for 10k updates without the readout and then alternate between memory and policy updates for another 40k. Sampling every third frame outperforms sampling every frame (58.2\% against 53.8\%) with a third of the cache, and anchors represented by frozen DINOv2 patch tokens bring no gain over the history alone (46.2\% against 49.9\%), whereas anchors from the native tower add 13.5 points.

\paragraph{Hosts without the history readout.}
\cref{tab:supp_hosts} gives the per-task results behind the ``w/o'' column of Tab.~\ref{tab:main} of the main paper, which lists the \phase versions: each host is trained with the same data, initialization and recipe as its \phase version, without the readout. X-VLA is listed in Tab.~\ref{tab:main} itself, and X-VLA with anchors only in \cref{tab:supp_all}. For the anchor-only QwenOFT, EventVLA~\cite{yang2026eventvla} reports 67.8\% with three cameras.

\begin{figure*}[t]
\centering
\includegraphics[width=\textwidth,trim=0 9bp 0 0,clip]{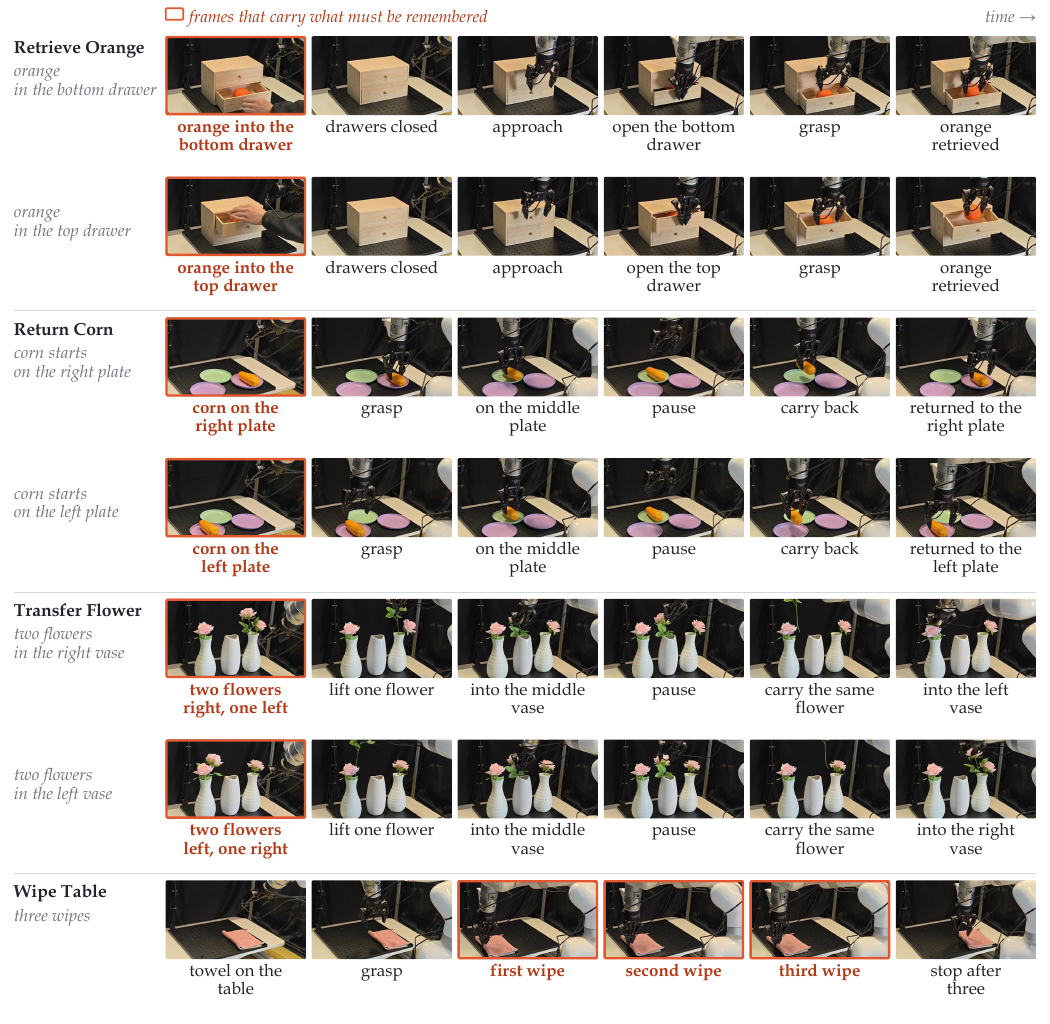}
\caption{\textbf{Real-robot rollouts of \pxvla.} One successful rollout for every case of every task, in chronological order. Outlined frames carry the information the policy must remember: the drawer that received the orange, the plate or vase arrangement at the start, and the wipes already made.}
\label{fig:supp_rollouts}
\vspace{-6pt}
\end{figure*}

\begin{table*}[t]
\caption{\textbf{Training recipes of memory policies}, as described in the original papers; the last column is the state of the policy's visual encoder while the memory is learned. PTP, VPWEM, PAM and SAM2Act+ adapt the encoder with short history or no memory and then freeze it; T$^2$Mem alternates memory and policy updates after a memory-free stage; Mem4Act first trains its memory with auxiliary targets derived from subgoal annotations.}
\label{tab:supp_recipes}
\centering
\small
\setlength{\tabcolsep}{6pt}
\begin{tabular}{@{}llll@{}}
\toprule
Method & Training & Extra supervision & Policy encoder \\
\midrule
PTP~\cite{torne2025ptp} & 3 stages & past-action loss & frozen \\
VPWEM~\cite{lei2026vpwem} & PTP stages & -- & frozen \\
PAM~\cite{hu2025pam} & 2 stages & reconstruction loss & frozen \\
SAM2Act+~\cite{fang2025sam2act} & 2 stages & -- & frozen \\
T$^2$Mem~\cite{liu2026t2mem} & alternating & -- & frozen \\
Gated Memory~\cite{gao2026gmp} & 4 steps & calibrated gate labels & fine-tuned \\
EventVLA~\cite{yang2026eventvla} & 1 run & VLM keyframe labels & fine-tuned \\
Mem4Act~\cite{zhang2026mem4act} & 2 stages & subgoal QA, keyframe recon. & frozen \\
MemER~\cite{sridhar2025memer} & 2 models & subtask, keyframe labels & frozen (planner) \\
Mem-0~\cite{chen2026rmbench} & 2 models & subtask annotations & -- \\
\midrule
\ours \phase (all hosts) & 1 run & -- & fine-tuned or frozen \\
\bottomrule
\end{tabular}
\end{table*}

\begin{table*}[t]
\caption{\textbf{Instructions of the real-robot tasks.}}
\label{tab:supp_real_tasks}
\centering
\small
\setlength{\tabcolsep}{6pt}
\begin{tabular}{@{}lp{0.72\linewidth}@{}}
\toprule
Task & Instruction \\
\midrule
Retrieve Orange & A person places an orange in one of two drawers and closes it. Open the drawer containing the orange and take the orange out. \\
Wipe Table & Pick up the towel and wipe the table three times. \\
Return Corn & An ear of corn is on either the left or the right plate. Move it to the middle plate, pause briefly, then return it to its original plate. \\
Transfer Flower & Three vases are arranged on the table. The middle vase is empty. One outer vase contains two flowers, and the other contains one. Move one flower from the vase containing two flowers to the middle vase, pause briefly, then move that same flower to the vase that initially contained one flower. \\
\bottomrule
\end{tabular}
\end{table*}

\paragraph{Closed-loop history swap.}
The experiment of Fig.~\ref{fig:state}c of the main paper uses \pxvla on Put Back Block, in which a block is moved from one of four mats to the centre, a button is pressed, and the block must be put back on the mat it came from. Each of 20 unseen scenes is run twice from the same state. At the first step at which the block lies at the centre and the button has been pressed, both runs discard the rest of the action chunk and replan. One run keeps its history; in the other, the past history tokens are replaced by those of a donor rollout whose block started on a different mat, placed at the recipient's temporal positions, while the token of the current frame is kept and later frames are appended as usual. Up to this step the two runs are identical, with the same actions and states over the preceding 196--213 steps, and at this step they receive the same images, proprioception, instruction and diffusion noise. A placement counts only if it passes the native success test of the task for the respective mat; Fig.~\ref{fig:state}c gives the outcomes.

\begingroup\widowpenalty=10000
\paragraph{Recurring views.}
Fig.~\ref{fig:state}a,b of the main paper shows the head-camera DINOv2 CLS of \pvm for four Put Back Block training episodes (347, 360, 350 and 344 frames) and the output of its history readout at each frame. t-SNE uses perplexity 30 and is fit separately for every episode and representation. The recurrence statistic of Sec.~\ref{sec:analysis} compares each frame by cosine similarity with all frames at least 15 steps earlier and is averaged over the four episodes. Among the frames of the last tenth of an episode, the most similar earlier frame lies in the first quarter for 63\% before the readout and 10\% after.

\par\endgroup

\paragraph{Training cost.}
The training step times of Fig.~\ref{fig:analysis}c of the main paper include data loading and the optimizer, with the history read from the cache. On X-VLA they are measured with batch 64 in bf16 on four H200 GPUs, over 100 updates after 100 warm-up updates: the step takes 169.5\,ms without the readout and 183.7\,ms with the broadcast readout, the form that \pvm uses ($+8.4\%$); with the cross-attention readout it takes 186.4\,ms ($+10.0\%$). On \pvm they are measured with batch 4 on one RTX~4090 and the 98 history frames of an average RMBench sample.

\paragraph{Inference cost.}
Each time in Fig.~\ref{fig:analysis}d of the main paper is the median of 30 action chunks (30 steps, 10 denoising steps, batch 1, FP32) and includes the DINOv2 pass on the current frame, input processing and the transfer of the actions; with stride 3, episodes of 30, 300 and 3{,}000 steps hold 11, 101 and 1{,}001 history tokens. The figure shows the cross-attention readout; the broadcast readout costs the same, 96.7--97.0\,ms against 88.0--88.2\,ms with the readout disabled at the three lengths.

\paragraph{RoboTwin~2.0 per task.}
\cref{tab:supp_robotwin} gives the per-task results behind Tab.~\ref{tab:robotwin} and Sec.~\ref{sec:robotwin} of the main paper for \pxvla on the 50 RoboTwin~2.0 tasks, with X-VLA as reported by the RoboTwin~2.0 leaderboard~\cite{robotwin2leaderboard}.

\paragraph{Other RMBench reports.}
Tab.~\ref{tab:main} of the main paper lists the methods with full nine-task results; further reports are as follows. Among the nine-task results reported by RMBench, EventVLA and HiMem-WAM~\cite{chen2026rmbench,yang2026eventvla,sun2026himemwam}, DP, ACT, the original MemoryVLA and HiMem-WAM reach 5.8, 5.9, 19.4 and 26.3\%.
PAM~\cite{hu2025pam} reports 4/81/67/17/42 on the five single-event tasks (average 42.2), ChainVLA~\cite{huang2026chainvla} reports 11/93/96/74/40 on the same five tasks (62.8), and WLA-0~\cite{yang2026wla0} reports 45/23/84/74 on the four multi-event tasks (56.5); on these subsets \pqwen obtains 79.0 and 74.8, respectively.
Chronos~\cite{zhou2026chronos} reports 98/98/99/93/29/96/2 on seven tasks without Observe \& Pick Up and Blocks Ranking Try (73.6), against 83.4 for \pqwen on the same tasks.

\paragraph{Training recipes of memory policies.}
\cref{tab:supp_recipes} compares how memory policies are trained, as described in the original papers, with the single training run of \phase (Sec.~\ref{sec:decouple} of the main paper).

\section{Real-robot experiments}
\label{sec:supp_real}

\paragraph{Training and evaluation.}
The platform, the tasks and the per-task successes are given in Sec.~\ref{sec:real} and Fig.~\ref{fig:real} of the main paper. X-VLA, MemoryVLA and \pxvla are each trained for 40k updates with batch 64 and predict absolute end-effector actions. \pxvla reads its history from the fixed camera. MemoryVLA is the QwenOFT-based implementation released with EventVLA~\cite{yang2026eventvla}, the one reported in Tab.~\ref{tab:main} of the main paper. \cref{tab:supp_real_tasks} lists the instructions of the four tasks, and \cref{fig:supp_rollouts} shows rollouts of \pxvla for every case of every task.

\section{In-context imitation}
\label{sec:supp_icl}

\paragraph{Protocol.}
The models of Tab.~\ref{tab:icl} and Sec.~\ref{sec:icl_exp} of the main paper all start from X-VLA-Pt and use the head camera; the readouts are those of Sec.~\ref{sec:icl}. Training pairs each target episode with a fixed demonstration from another episode of the same task, on the seven training tasks of LIBERO-ICL (319 episodes, 20k updates, batch 64); the three evaluation tasks and their demonstrations are never seen in training. Demonstration tokens use stride 3 plus the final frame; history tokens use stride 3 plus the current frame. Each readout is a zero-initialized cross-attention residual (width 768, 12 heads). Evaluation uses action chunks of 30 steps at 20\,Hz and a horizon of 300 control steps. Each held-out task is evaluated with three demonstrations $\times$ 50 initial states, and each rollout sees one demonstration; models without demonstration input are evaluated on the 50 initial states per task.

\end{document}